\documentclass[sigconf]{acmart}

\copyrightyear{2027}
\acmYear{2027}
\setcopyright{cc}
\setcctype{by}
\acmConference[HRI '27]{Proceedings of the 2027 ACM/IEEE International Conference on Human-Robot Interaction}{March 08--12, 2027}{Santa Clara, CA, USA}
\acmBooktitle{Proceedings of the 2027 ACM/IEEE International Conference on Human-Robot Interaction (HRI '27), March 08--12, 2027, Santa Clara, CA, USA}
\acmDOI{10.1145/3833868.3874466}
\acmISBN{979-8-4007-2893-8/2027/03}

\begin{document}

\title{Failure Has a Footprint: Rethinking Sidewalk Robot Failure in Public Space}

\author{Kaizhen Tan}
\orcid{0009-0002-6459-578X}
\affiliation{%
  \institution{New York University}
  \city{New York}
  \state{NY}
  \country{USA}
}
\affiliation{%
  \department{Shanghai Key Laboratory of~Urban~Design and~Urban~Science}
  \institution{NYU Shanghai}
  \city{Shanghai}
  \country{China}
}
\email{kt3275@nyu.edu}

\author{Tim Guangyu Wu}
\orcid{0009-0001-8375-8364}
\affiliation{%
  \institution{New York University}
  \city{New York}
  \state{NY}
  \country{USA}
}
\affiliation{%
  \department{Shanghai Key Laboratory of~Urban~Design and~Urban~Science}
  \institution{NYU Shanghai}
  \city{Shanghai}
  \country{China}
}
\email{gw923@nyu.edu}

\author{Diyu Zheng}
\orcid{0009-0001-1604-0504}
\affiliation{%
  \institution{New York University}
  \city{New York}
  \state{NY}
  \country{USA}
}
\affiliation{%
  \department{Shanghai Key Laboratory of~Urban~Design and~Urban~Science}
  \institution{NYU Shanghai}
  \city{Shanghai}
  \country{China}
}
\affiliation{%
  \institution{Wenzhou University}
  \city{Wenzhou}
  \state{Zhejiang}
  \country{China}
}
\email{dz2720@nyu.edu}

\author{ChengHe Guan}
\orcid{0000-0002-5997-418X}
\affiliation{%
  \department{Shanghai Key Laboratory of~Urban~Design and~Urban~Science}
  \department{Division of Arts and~Sciences}
  \institution{NYU Shanghai}
  \city{Shanghai}
  \country{China}
}
\email{cg157@nyu.edu}

\renewcommand{\shortauthors}{Kaizhen Tan, Tim Guangyu Wu, Diyu Zheng, and ChengHe Guan}

\begin{abstract}
As service robots enter public streets, their failures raise new challenges for
the management of shared public space. A stopped sidewalk robot can increase
spatial and social burdens by obstructing pedestrian access and
disproportionately affecting disabled pedestrians who depend on continuous
accessible routes. Prior HRI research has examined how
robots communicate failure, seek help, and recover, yet the stopping positions
of failed robots, their impacts on pedestrian accessibility, and the subsequent
restoration of pedestrian access have received less attention. We present a
multi-scale analytical framework for public robot failure based on three
complementary capacities: robotic residual mobility, urban spatial affordance,
and institutional restoration capability. We examine these capacities through
robot-level simulation, a spatial audit of sidewalk networks, and analysis of
robot regulations and municipal obstruction records. Simulation results show
that limited residual mobility can substantially improve pedestrian clearance.
With a 2~m repositioning budget, maximizing clear width leaves similar
pedestrian clearance to access-aware repositioning but obstructs accessibility
features in 16.8\% of stops, compared with 0.6\%. The benefits of residual
mobility are constrained by urban spatial affordance: 28.0\% of New York's
sidewalk length lies on segments with no width-compliant stopping position,
with the nearest qualifying segments often beyond the reach of local
repositioning. Recent city rules impose 30-minute limits on robot idling or
malfunction response, while municipal records of other sidewalk obstructions
show days-scale administrative closure and rarely establish when access was
restored. Together, these findings show that safe failure handling
depends on the broader robot--city--institution system, requiring coordination
across onboard fallback strategies, urban deployment conditions, and
institutional processes for restoring pedestrian access.
\end{abstract}



\begin{teaserfigure}
  \centering
  \includegraphics[width=\textwidth,trim=0 2bp 0 2bp,clip,alt={A two by two grid of isometric drawings of the same stretch of sidewalk, with a low building line, a curb, a narrow strip of roadway, and a curb ramp colored purple with a yellow tactile warning strip at the curb; a key names both surfaces. In each cell a small white delivery robot with a red flag has stopped, and a green arrow with a dashed line along the block measures the clear sidewalk left between the robot and the building line. The top row is labeled sufficient clear width and the bottom row insufficient clear width. In the left column the robot has stopped away from the ramp; in the right column it overlaps the ramp. The top-left cell is marked with a green check mark and the words meets both criteria. The other three carry red crosses labeled feature conflict, width conflict, and width and feature conflict. A top-down diagram beside each row shows who fits within the clear band left by the robot.}]{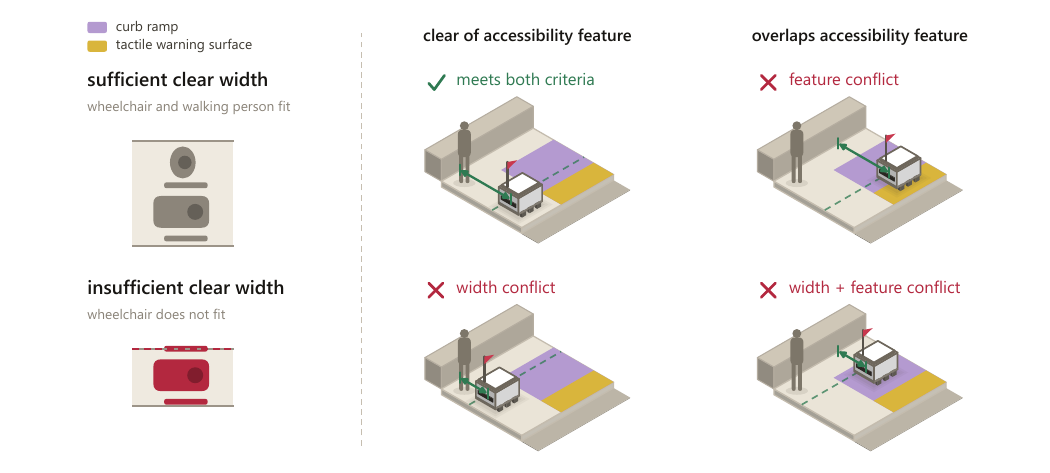}
  \caption{Two geometric criteria for evaluating a failed sidewalk robot's
  stopping position. A stopped robot must leave sufficient clear width for
  pedestrian passage while keeping accessibility features such as curb ramps
  and tactile warning surfaces unobstructed. The four scenarios illustrate how
  different stopping positions and orientations can satisfy or violate either
  criterion. Only the top-left scenario meets both criteria.}
  \Description{A two by two grid of isometric drawings of the same stretch of
  sidewalk, with a low building line, a curb, a narrow strip of roadway, and a
  curb ramp colored purple with a yellow tactile warning strip at the curb; a
  key names both surfaces. In each cell a small white delivery robot with a red
  flag has stopped, and a green arrow with a dashed line along the block
  measures the clear sidewalk left between the robot and the building line. The
  top row is labeled sufficient clear width and the bottom row insufficient
  clear width. In the left column the robot has stopped away from the ramp; in
  the right column it overlaps the ramp. The top-left cell is marked with a
  green check mark and the words meets both criteria. The other three carry red
  crosses labeled feature conflict, width conflict, and width and feature
  conflict. A top-down diagram beside each row shows who fits within the clear
  band left by the robot.}
  \label{fig:teaser}
\end{teaserfigure}

\maketitle

\section{Introduction}

Sidewalk delivery robots can fail in the same public spaces where pedestrians travel. In September 2026, Serve Robotics told the city council of Glendale, California, that one in 500 of its deliveries fails for technical or other reasons, with each of its 15 robots in the city handling about 20 orders a day \cite{glendale2026pilot}. At this rate, the fleet would experience approximately one failed delivery every two days. Not every failed delivery leaves a robot stranded, but the company's annual report describes on-site intervention for robots that are damaged or out of power, as well as remote assistance for robots that meet a blocked path \cite{serve2024operations}. When an interruption leaves a robot stopped on a sidewalk, it continues to occupy pedestrian space until it moves again or is retrieved.

Where the robot comes to rest determines who can still pass. In one documented case, a robot stopped on a curb ramp and kept a wheelchair user from leaving the roadway \cite{bennett2021crowded,han2024codesign}. Such encounters show why a collision-free stop can still create an access barrier. A gap that permits some pedestrians to pass may not accommodate a wheelchair, and leaving sufficient clear width beside the robot does not compensate for blocking a curb ramp or boarding area. The burden on pedestrians, including those who have not chosen to interact with the robot, depends on its final position, sidewalk geometry, and dwell time.

HRI research offers a detailed account of failure as an interaction. It models how failures are communicated, understood, and resolved \cite{honig2018understanding}, and it has examined how public robots express uncertainty \cite{yu2025peek}, ask bystanders for help \cite{yu2024playful}, and recognize errors from observers' reactions \cite{parreira2026whyface}. Less attention has been paid to pedestrian accessibility during the period in which a failed robot remains stopped in public space.

We study this period as an occupation of public space whose consequences depend on three capacities. \textbf{Robotic residual mobility} is the movement that a robot can still perform after a failure. \textbf{Urban spatial affordance}  is the capacity of the surrounding sidewalk to accommodate a stopped robot while preserving pedestrian access. \textbf{Institutional restoration capability} is the ability of operators and public agencies to remove the obstruction and verify that pedestrian access has been restored. The three capacities jointly shape how a failure affects pedestrian access. Residual mobility can produce a compliant stop only when a suitable position exists within reach. When no such position is reachable, restoring obstructed access requires external intervention.

We examine these capacities through three complementary studies. Study~1 asks how a robot should use a small amount of remaining movement. Pulling over, the usual fallback of road vehicles, can leave more room to pass while blocking the only curb ramp, so we compare it with five other stopping policies in 10{,}000 simulated failures. Study~2 audits 17{,}136~km of New York sidewalk for positions where a stopped robot would leave enough width, and it relates the result to pedestrian demand and navigation suitability. Study~3 reviews the rules that five US jurisdictions apply to sidewalk robots and analyzes 79{,}303 municipal reports on other sidewalk obstructions to see how a city handles and records them.

The paper makes three contributions. First, it defines the \emph{terminal footprint} of a failed robot, establishes two geometric criteria for evaluating its impact on pedestrian accessibility, and develops a framework linking the consequences of failure to three capacities. Second, it examines how each capacity can limit pedestrian access through controlled simulation, a city-scale sidewalk audit, and an analysis of regulations and municipal obstruction records. Third, it identifies design and deployment implications for stopping objectives, route screening, and operator records, and specifies the data and data holders needed for future deployment studies.

\section{Related Work}
\label{sec:related}

\subsection{Robots in Public Space}
Research on human-aware navigation studies how a robot should move around people \cite{kruse2013humanaware}. Field and video studies show that pedestrians often adjust their behavior to accommodate robots. Yu et al.\ analyze online videos of delivery robots meeting other road and sidewalk users \cite{yu2024videos}, and Pelikan et al.\ describe how passers-by and street workers grant passage to robots by adjusting their own activities \cite{pelikan2024encountering}. Cheon and Shin interpret such yielding as a form of robot privilege \cite{cheon2025walkalong,cheon2026robotlabor}. Brown et al.\ document disruptions caused by cleaning robots in an airport \cite{brown2026walking}. Interviews with disabled activists, officials, and companies show how scooters and delivery robots create obstacles for people with disabilities \cite{bennett2021crowded}. People with mobility disabilities express concerns about competing with robots for limited sidewalk space \cite{han2024codesign}, and co-design workshops with disabled participants call for robots that adapt to diverse needs \cite{boadi2026pluriversal}. The burden of accommodating robots thus differs across pedestrians, especially for those without another accessible route. We examine this burden when a failed robot occupies pedestrian space.

\subsection{Failure, Fallback, and Recovery}
Failures in automated systems can impose burdens on nearby people. Lee et al.\ describe the stop-gap labor that workers perform to manage unexpected robot errors \cite{lee2025stopgap}, and urban robots can be designed to ask passers-by for help \cite{yu2024playful}. Where a robot stops also shapes the consequences of a failure. For automated vehicles, the minimal risk condition usually means slowing down or stopping, and documented incidents show that such stops can obstruct traffic and create accessibility problems \cite{tandon2026stopping}. Sidewalk robots also differ in what they can still do after an interruption. Cartken reports that its robots can complete a street crossing after losing the monitoring connection \cite{cartken2023milestones}, while a robot that loses power may become immobilized. We examine how residual mobility can preserve pedestrian access and when external assistance becomes necessary.

\subsection{Sidewalk Accessibility and Deployment}
Hara et al.\ and Project Sidewalk use crowdsourcing and street imagery to identify accessibility barriers \cite{hara2013crowdsourcing,saha2019projectsidewalk}. A parallel line of work evaluates streets for robots. The Robotability Score combines expert-weighted indicators into a measure of how suitable a street is for robot navigation \cite{franchi2025robotability}, and other work simulates urban micromobility \cite{wu2025urbansim}, selects socially appropriate paths \cite{fang2026etiquette}, or uses robots to survey sidewalks \cite{tong2026walkability}. Cities are also developing rules for sidewalk robot deployment \cite{kovacic2024regulating}. Existing robot deployment research primarily examines navigation suitability. Whether the same street can accommodate a stopped robot while preserving pedestrian access remains less understood.

\section{Framework and Definitions}
\label{sec:concept}

\paragraph{Terminal footprint.}
A \emph{terminal pose} $p=(x,y,\theta)$ is the position and orientation in which a robot comes to rest after any fallback movement. Its \emph{terminal footprint} $F(p)$ is the ground area occupied by the robot at that pose, and its dwell time $T$ is the duration for which it remains there.

\paragraph{Two criteria.}
We evaluate a terminal footprint using two geometric criteria (Figure~\ref{fig:teaser}). Residual clear width is the bottleneck width of the widest continuous passage that remains around $F(p)$. A pose is \textbf{width-compliant} when this width is at least a threshold $\tau$, and otherwise it has a width conflict. A \textbf{feature conflict} occurs when $F(p)$ overlaps a curb ramp, its tactile warning surface or crossing approach, the apron of a building entrance, or a bus boarding area. A pose is \textbf{compliant} when it has neither conflict. Our primary threshold is $\tau=1.22$~m, the minimum width of a pedestrian access route in the US guidelines for the public right-of-way (PROWAG) \cite{prowag2023}. Studies~1 and~2 also report the 0.915~m minimum of the 2010 ADA Standards \cite{ada2010}, and Study~2 adds the 1.50~m and 2.00~m values of UK guidance \cite{inclusivemobility2021}. Compliance here refers to these geometric criteria rather than full accessibility, which also depends on slope, surface, sightlines, and the needs of each person \cite{hamraie2017buildingaccess}.

\begin{figure*}[t]
  \centering
  \includegraphics[width=\textwidth,alt={Three panels under a shared color key for six stopping policies. The first shows lines of width conflicts against the repositioning budget; all six lines start at 65 percent at a budget of zero, where every policy coincides with stop in place. Stop in place stays at 65 percent, the two pull-over policies stay near 40 percent, minimize delay falls to about 32 percent, and maximize width and access-aware fall to 23 and 24 percent at two meters and to 17 percent at five meters; labels mark 65 percent for stop in place and 31, 24 and 17 percent for access-aware at one, two and five meters. The second shows horizontal box plots of residual clear width at two meters, with lines at 0.915 and 1.22 meters. Maximize width and access-aware have similar boxes with medians near 2 meters, while stop in place has a median of 1 meter. Columns beside the boxes list feature conflicts and the share that meets both criteria: 17.3 and 30.9 percent for stop in place, 11.1 and 53.8 for pull over to curb, 17.2 and 49.6 for pull over to building, 16.2 and 56.1 for minimize delay, 16.8 and 64.7 for maximize width, and 0.6 and 75.9 for access-aware. The third shows stacked bars. The robot-resolvable share grows from 31 to 83 percent between a budget of zero and five meters, the reach-limited share falls from 59 to 8 percent, and the street-limited share stays at 10 percent.}]{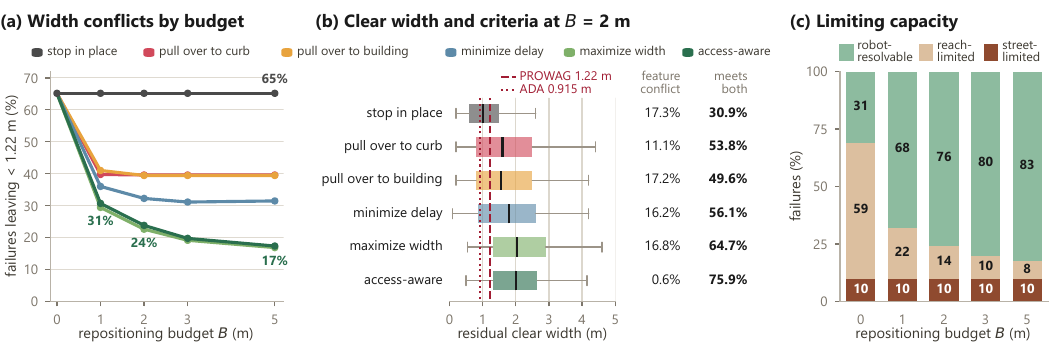}
  \caption{Study~1, simulated failures. (a) Share of failures leaving less than 1.22~m of clear width, by repositioning budget; at $B=0$, every policy stops in place. (b) Residual clear width at $B=2$~m, with quartiles (boxes) and 5th and 95th percentiles (whiskers); the columns give the shares with a feature conflict and meeting both criteria. (c) Failures by limiting capacity: a compliant pose is reachable (robot-resolvable), exists on the block out of reach (reach-limited), or does not exist (street-limited).}
  \Description{Three panels under a shared color key for six stopping policies.
  The first shows lines of width conflicts against the repositioning budget;
  all six lines start at 65 percent at a budget of zero, where every policy
  coincides with stop in place.
  Stop in place stays at 65 percent, the two pull-over policies stay near 40
  percent, minimize delay falls to about 32 percent, and maximize width and
  access-aware fall to 23 and 24 percent at two meters and to 17 percent at five
  meters; labels mark 65 percent for stop in place and 31, 24 and 17 percent for
  access-aware at one, two and five meters. The second shows horizontal box plots of residual clear width at two
  meters, with lines at 0.915 and 1.22 meters. Maximize width and access-aware
  have similar boxes with medians near 2 meters, while stop in place has a median
  of 1 meter. Columns beside the boxes list feature conflicts and the share that
  meets both criteria: 17.3 and 30.9 percent for stop in place, 11.1 and 53.8 for
  pull over to curb, 17.2 and 49.6 for pull over to building, 16.2 and 56.1 for
  minimize delay, 16.8 and 64.7 for maximize width, and 0.6 and 75.9 for
  access-aware. The third shows stacked bars. The robot-resolvable share grows
  from 31 to 83 percent between a budget of zero and five meters, the
  reach-limited share falls from 59 to 8 percent, and the street-limited share
  stays at 10 percent.}
  \label{fig:study1}
\end{figure*}

\paragraph{Repositioning budget.}
Residual mobility is a broad capability that involves drive, power, sensing, and control. We operationalize it as a \emph{repositioning budget} $B$, a distance-equivalent allowance in meters for movement after a failure. Distance can be compared directly with sidewalk width, ramp position, and furniture spacing, whereas a budget in time or energy would require further assumptions about speed, power, and the type of fault. $B=0$ describes an immobilized robot, and $B>0$ covers cases such as a robot that has lost its communication link but keeps onboard control and a stored map. Because public data on sidewalk robot failure locations and remaining mobility are unavailable to us, the failures in Study~1 are simulated and the values of $B$ represent hypothetical budgets. Moving pedestrians and degraded sensing may further constrain reachable poses but are not modeled here.

\paragraph{Limiting capacity.}
The framework classifies failures by the capacity that limits a compliant stop. Let $C$ be the set of compliant poses on the block where the robot fails, and let $R_B$ be the set of poses that it can reach with budget $B$. A failure is \textbf{robot-resolvable} if $R_B$ contains a compliant pose. It is \textbf{reach-limited} if compliant poses exist on the block but none lies in $R_B$, and \textbf{street-limited} if $C$ is empty. In the last two cases, the robot can at best reduce the obstruction. Restoring obstructed access then requires external intervention, and the pedestrian burden increases with dwell time $T$. Each class points to a different remedy: an appropriate stopping objective for robot-resolvable failures, more movement or outside help for reach-limited ones, and alternative deployment routes or faster retrieval for street-limited ones.

\section{Study 1: Repositioning After a Failure}
\label{sec:study1}

\subsection{Method}
\label{sec:study1-method}
Study~1 examines how residual mobility can preserve pedestrian access and how its effectiveness depends on the stopping objective. We simulate 25 failures in each of 400 sidewalk corridors of 80~m, 10{,}000 in all, with widths drawn from 437{,}097 measured New York segments between 1 and 8~m wide \cite{sidewalkwidthsnyc}. Each block has curb ramps at both ends and, on average, one entrance with an apron up to 1.5~m deep every 12~m on commercial blocks (55\% of cases) or every 25~m on residential blocks; 35\% of blocks have a bus boarding area. Furniture of eleven types is then placed at random along the curb or the building line, clear of the access features. Sidewalk width varies along each block around the sampled value. The reference body measures $0.68\times0.57$~m, the published size of a Starship robot \cite{swisspost2017starship}, and we also test larger bodies. The robot follows the middle of the widest free passage and fails at a random point along the block.

Each failure is evaluated under six policies. \textbf{Stop in place} is a fixed baseline. \textbf{Pull over to curb} and \textbf{pull over to building} move the robot sideways, without turning, to the reachable pose nearest the curb or the building line. \textbf{Minimize delay} and \textbf{maximize width} choose the reachable pose with the least added pedestrian delay and with the largest residual clear width, respectively; among equal scores, they take the pose nearest the building line. \textbf{Access-aware} ranks poses lexicographically. It first prioritizes poses without feature conflicts and then ranks poses into three clearance tiers: at least 1.22~m, 0.915~m to below 1.22~m, and below 0.915~m. Within a tier, it maximizes $\min(w,2)-\min(d,1000)/1000$, where $w$ is clear width in meters and $d$ is added pedestrian delay in person-seconds.

Candidate poses lie on a grid with steps of 0.05~m along the sidewalk and 0.10~m across it, with the long axis of the robot along or across the walkway, and must not overlap furniture or extend beyond the sidewalk. The set $C$ of Section~\ref{sec:concept} contains every compliant candidate on the block. A pose is reachable when its longitudinal and lateral displacement, plus 0.40~m for a change of orientation, does not exceed $B\in\{1,2,3,5\}$~m and the path is free of furniture. The rotation penalty approximates the additional maneuvering needed to change orientation; setting it to 0 or 1~m changes the share of compliant stops by at most 0.3 percentage points. The path runs along the sidewalk first and then sideways to the destination. Clear width is approximated by the widest free gap beside the robot at the narrowest cross-section within 0.30~m of its body. For all 240 stop-in-place footprints that we sampled, a connectivity-based bottleneck measure gives the same classification at 1.22~m ($r=0.9998$). Added delay is estimated from clear width, demand, and dwell time in a bounded-diversion model: a passage serves up to 1.3 pedestrians per second per meter of clear width beyond 0.40~m and none below 0.55~m, pedestrians who pass slow to as little as 0.3~m/s over 1.3~m and queue for at most 15~s, and excess demand is modeled as roadway diversion at a cost of 8~s per pedestrian. The added delay is the difference in delay per second from the same passage without the robot, multiplied by the dwell time. We assume a median demand of 0.70 persons per second on commercial and 0.12 on residential blocks and a median dwell time of 10~minutes.

The comparison examines the trade-offs between stopping objectives under identical geometry, initial pose, budget, demand, and dwell time. We report 95\% confidence intervals using a corridor-level bootstrap to account for shared geometry.

\subsection{Results}
\paragraph{Effect of movement.}
In the reference condition, stopping in place leaves less than 1.22~m of clear width in 65.2\% of failures (95\% CI 61.8--68.6\%) and less than 0.915~m in 48.1\%. With a 2~m budget, access-aware repositioning lowers these shares to 23.8\% (20.8--26.9\%) and 15.2\%. Part of the remaining conflicts concern passages that were already narrow before the robot stopped; the conflicts that the stop itself creates, at passages at least 1.22~m wide without the robot, fall from 44.8\% to 11.3\% of failures. Most of the gain comes from the first meter of movement, which reduces width conflicts to 30.7\%. A 5~m budget reduces this share further to 17.3\% (Figure~\ref{fig:study1}a).

\begin{figure*}[t]
  \centering
  \includegraphics[width=\textwidth,alt={Three panels. The first is a map of New York colored from green to red; Manhattan and inner Brooklyn are mostly green, while Staten Island and eastern Queens contain many yellow and orange cells. The second lists shares: by demand grade 5, 10, 14, 22 and 34 percent from global to baseline; by area 4 percent on the Upper East Side, 6 in Midtown, 14 in Downtown Brooklyn and 52 in residential Staten Island; and in a width-only screen 17 percent in New York, 42 in Seattle and 79 in Nashville. The third shows four declining curves of coverage against robot width, at 75, 65, 54 and 34 percent for a 60 centimeter robot.}]{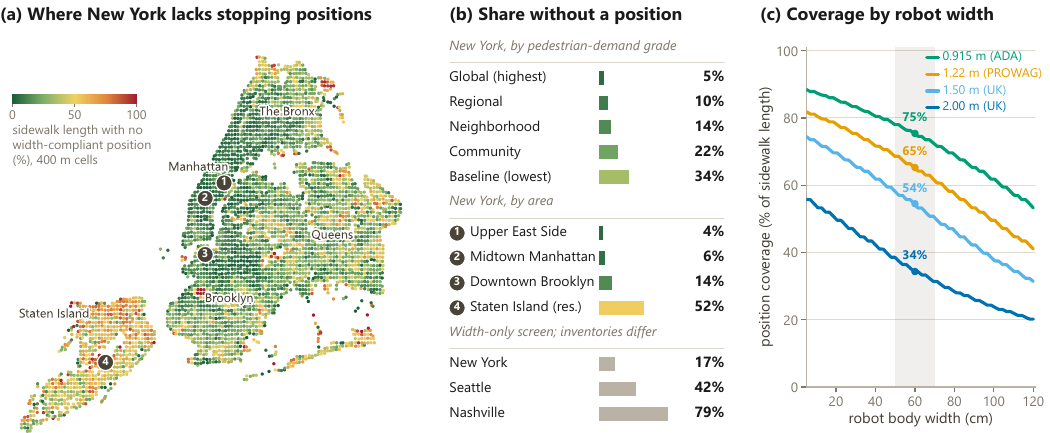}
  \caption{Study~2, measured sidewalks. (a) Share of New York sidewalk length on segments with no width-compliant position, for a 0.60~m robot and $\tau=1.22$~m, in cells of about 400~m. (b) The same share by demand grade and area; gray rows use a width-only screen. (c) Position coverage in New York by robot width and clear-width threshold; the band marks 0.50--0.70~m.}
  \Description{Three panels. The first is a map of New York colored from green
  to red; Manhattan and inner Brooklyn are mostly green, while Staten Island and
  eastern Queens contain many yellow and orange cells. The second lists shares:
  by demand grade 5, 10, 14, 22 and 34 percent from global to baseline; by area
  4 percent on the Upper East Side, 6 in Midtown, 14 in Downtown Brooklyn and 52
  in residential Staten Island; and in a width-only screen 17 percent in New
  York, 42 in Seattle and 79 in Nashville. The third shows four declining curves
  of coverage against robot width, at 75, 65, 54 and 34 percent for a 60
  centimeter robot.}
  \label{fig:study2}
\end{figure*}

\paragraph{Effect of the objective.}
The stopping objective determines where this movement takes the robot (Figure~\ref{fig:study1}b). Maximize width and access-aware leave similar clearance, with medians of 2.05 and 2.00~m, and both leave width conflicts in about a quarter of cases (22.6\% and 23.8\%). Their feature conflict rates differ substantially. Maximize width overlaps an access feature in 16.8\% of cases, mostly at a building entrance, whereas access-aware does so in 0.6\%. As a result, 75.9\% of access-aware stops meet both criteria, compared with 64.7\% for maximize width and 30.9\% for stopping in place. Pulling over to the curb meets both criteria in 53.8\% of cases. Because it moves the robot only sideways, it cannot leave a narrow stretch of sidewalk, and a width conflict remains in 39.6\% of cases. Minimizing delay achieves 56.1\% compliance. The objective minimizes incremental delay without directly penalizing width conflicts, and 80.0\% of its width conflicts occur at passages that were already narrower than 1.22~m.

\paragraph{Limiting capacity.}
At $B=2$~m, 75.9\% of failures (95\% CI 72.9--\allowbreak 78.9\%) are robot-resolvable (Figure~\ref{fig:study1}c). Another 14.3\% are reach-limited, with the nearest compliant pose at a median cost of 4.3~m, and the remaining 9.8\% are street-limited. A larger budget reduces only the reach-limited share, which falls from 59.4\% without movement to 7.7\% at 5~m.

\paragraph{From simulated to measured streets.}
Before accounting for furniture, the minimum sidewalk width required in Study~2 is 2.12~m, the sum of robot width, threshold, and frontage allowance (Section~\ref{sec:study2}). The simulated corridors allow us to evaluate this width condition against explicit stopping-pose calculations. Applied to the width from which each corridor was built, the condition rules out 85 of the 400 corridors, including all 39 that contain no compliant pose. Most of the other 46 fail only because of the frontage allowance, which the simulation does not model. In the corridors that the condition rules out, 72.9\% of failures still leave a width conflict at $B=2$~m, compared with 10.5\% in the other corridors. These corridors account for 65.2\% of all remaining width conflicts at 2~m (57.8--71.2\%) and for 84.1\% at 5~m, or 59.2\% and 82.6\% at the 0.915~m threshold.

\begin{table}[t]
  \caption{Share of failures that meet both criteria at $B=2$~m under alternative conditions (\%).}
  \label{tab:sensitivity}
  \small
  \IfDocumentMetadataT{\tagpdfsetup{table/header-rows={1,2}}}
  \begin{tabular}{@{}l@{\hspace{0.7em}}r@{\hspace{0.9em}}r@{\hspace{0.9em}}r@{\hspace{0.9em}}r@{}}
    \toprule
    & Stop in & Pull over & Maximize & Access- \\
    Condition & place & to curb & width & aware \\
    \midrule
    Reference & 30.9 & 53.8 & 64.7 & 75.9 \\
    Half the access features & 32.9 & 55.3 & 70.0 & 75.9 \\
    Twice the access features & 27.5 & 46.8 & 54.0 & 75.2 \\
    Failures at narrow passages & 14.9 & 25.4 & 56.6 & 61.8 \\
    Failures near curb ramps & 27.6 & 34.0 & 54.9 & 78.4 \\
    Travel on the curb side & 53.0 & 53.8 & 66.2 & 75.7 \\
    Travel on the building side & 47.6 & 54.7 & 63.8 & 76.1 \\
    Map lacks 25\% of features & 31.2 & 53.8 & 64.5 & 72.7 \\
    Map lacks all features & 31.2 & 53.8 & 64.5 & 64.3 \\
    Body of $1.00\times0.70$~m & 28.5 & 50.4 & 60.9 & 72.2 \\
    Body of $1.20\times0.80$~m & 26.2 & 47.3 & 57.3 & 68.4 \\
    \bottomrule
  \end{tabular}
\end{table}

\paragraph{Sensitivity.}
Table~\ref{tab:sensitivity} shows that the baseline depends on the assumed line of travel. When robots travel along the curb or building side of the passage, stopping in place leaves a width conflict in 40.6\% or 42.1\% of failures instead of 65.2\%, while the access-aware share stays near 24\%, so repositioning gains 17 or 18 points instead of 41. Near curb ramps, pulling over to the curb ends on a feature in 50.7\% of cases, the situation described in Section~1. The advantage of access-aware over maximize width grows with the number of access features, from 5.9 points at half the reference density to 21.2 points at twice the density, and it depends on map completeness. We remove features from the robot's map while evaluating stops against the full layout: when a quarter of the features are missing, feature conflicts rise from 0.6\% to 5.5\%, and when the map contains no access features, access-aware performs like maximize width. Larger bodies reduce compliance rates across policies by approximately 2 to 8 percentage points. With ties broken by least movement or toward the curb instead of the building line, maximize width still ends on an access feature in 15.2\% and 14.0\% of cases (16.8\% under the reference rule, 0.6\% for access-aware), and the order of the policies is unchanged. If an outage stopped two access-aware robots independently on the same block, at least one width conflict would remain in 32.4\% of cases instead of 23.8\%.

\section{Study 2: Stopping Space on Real Streets}
\label{sec:study2}

\subsection{Method}
Study~2 examines where sidewalks provide width-compliant stopping positions. We analyze 456{,}286 New York sidewalk segments covering 17{,}136~km with recorded widths \cite{sidewalkwidthsnyc} and assign each recorded object to the nearest segment within 4~m: 622{,}394 of 652{,}173 street trees \cite{nyctreecensus} and 171{,}835 of 202{,}829 objects in eight municipal inventories \cite{nycopendata}. A longitudinal position is width-compliant for a robot of width $w_r$ when
\begin{displaymath}
W\geq w_r+\tau+f+\ell,
\end{displaymath}
where $W$ is the recorded sidewalk width, $f$ is an allowance for building-side elements such as stoops and doors, and $\ell$ is the lateral extent of a recorded object at that position. We use $w_r=0.60$~m, close to the reference body of Study~1, and $f=0.30$~m, which we vary because no inventory records it. Object positions are recorded, while object sizes are nominal (lateral by longitudinal, in meters): tree pit $1.52\times3.05$ \cite{nycparkstrees}, bus shelter $1.50\times4.60$, newsstand $1.30\times3.40$, seating $0.65\times1.80$, bicycle parking $0.60\times1.80$, litter basket $0.60\times0.60$, hydrant $0.40\times0.40$, kiosk $0.30\times1.20$, and parking meter $0.30\times0.40$. Within each segment, we estimate the qualifying length from the nominal longitudinal extents of its objects, capping occupied and qualifying lengths at the segment length without reconstructing overlaps between objects. We report the share of sidewalk length on segments with \textbf{no width-compliant position} and the \textbf{position coverage}, the share of length made up of qualifying positions.

To test the effect of curb ramps, we remove a stretch as long as the recorded ramp width (median 1.23~m) beside each of the 217{,}679 ramps in the city's inventory, 97.2\% of which match a segment within 6~m \cite{nycramps}. We group 90.7\% of sidewalk length by the pedestrian-demand grade that the transportation department assigns to the adjacent street \cite{nycdemand}. For a rough weighting by foot traffic, we multiply the length in each grade by the median volume at the city's counting sites on such streets \cite{nycpedcounts}. We also compare stopping space with the public Robotability scores of August 2026 \cite{franchi2025robotability,robotability2026data}. Points every 4~m along each sidewalk segment take the score of the nearest scored segment within 6~m, and their mean becomes the segment's score; 452{,}252 of the 456{,}286 segments, with 99.7\% of sidewalk length, receive a score. Finally, to relate stopping space to a repositioning budget, we connect segments at their endpoints and compute the distance from each nonqualifying position to the nearest qualifying segment, using a uniform allowance of 0 or 0.9~m for frontage and furniture. The network does not include street crossings.

Seattle \cite{seattlesidewalks} and Nashville \cite{nashvillesidewalks} publish sidewalk widths but no comparable furniture inventories. For cross-city comparison, we apply the same width-only screen, $W\geq w_r+\tau$, to all three cities, excluding furniture and frontage constraints.

\subsection{Results}
\paragraph{Availability.}
Under the reference assumptions, 28.0\% of New York's sidewalk length (4{,}804~km) lies on segments with no width-compliant position, with substantial spatial variation (Figure~\ref{fig:study2}a). 65.3\% of the length consists of qualifying positions. The first share is 17.5\% at the 0.915~m threshold and 39.7\% at 1.50~m, and it rises from 17.5\% to 41.1\% as the frontage allowance grows from 0 to 0.60~m. Excluding positions beside recorded curb ramps changes the result very little (28.1\% without a position, 64.1\% coverage).

\paragraph{Pedestrian demand.}
The shortfall is concentrated on streets with low pedestrian-demand grades (Figure~\ref{fig:study2}b). The share without a position rises from 4.9\% on streets of the highest demand grade to 34.0\% on those of the lowest. Weighting sidewalk length by pedestrian counts therefore lowers the share on graded streets from 27.1\% to 19.0\% if the lowest grade, which has no counting site, is weighted like the grade above it, and to 13.8\% if it is weighted at zero. Stopping-space availability also varies across neighborhoods, with shortfalls of 6\% in Midtown Manhattan and 52\% in residential Staten Island.

\paragraph{Navigation and stopping.}
The Robotability Score shows little association with stopping-space availability in New York, although sidewalk width is one of its indicators \cite{franchi2025robotability}. Across the matched segments, without weighting by length, the rank correlation between a segment's score and its share of qualifying positions is $\rho=-0.06$. Even within the fifth of sidewalk length that scores highest, 24.8\% has no width-compliant position.

\paragraph{Distance to the next position.}
For nonqualifying segments, the nearest qualifying segment is often beyond local repositioning range. The median distance to a qualifying segment is 29 to 52~m, depending on the width allowance. The median excludes segments that are not connected to any qualifying segment, which make up 1.2 to 11.6\% of sidewalk length. Raising the budget from 0 to 2~m brings only a further 0.8 to 1.2\% of sidewalk length within reach of such a segment.

\paragraph{Robot width and other cities.}
Coverage in New York declines gradually with robot width, from 68.6\% at 0.50~m to 61.8\% at 0.70~m (Figure~\ref{fig:study2}c). Seattle and Nashville show sharper threshold effects because their recorded widths cluster at nominal values. In Nashville, 64.6\% of sidewalk length is recorded as 5~ft (1.52~m), which leaves room for a 0.60~m robot only under the 0.915~m threshold, and in Seattle, 49.7\% is recorded as 6~ft (1.83~m), only 9~mm more than the 1.82~m needed at 1.22~m. Widening the robot from 0.60 to 0.61~m therefore raises Seattle's share without a position from 41.9\% to 91.5\%. A body width that suits one city can thus leave little stopping space in another. Yet the codes of Washington, D.C., and Washington State cap the weight and speed of sidewalk robots and set no limit on width \cite{dccode2026,rcw4675}.

\begin{table*}[t]
  \caption{Sidewalk robot rules on failure handling, pedestrian access, and reporting in five US jurisdictions.}
  \label{tab:rules}
  \small
  \begin{tabular}{@{}p{0.155\textwidth}p{0.285\textwidth}p{0.295\textwidth}p{0.20\textwidth}@{}}
    \toprule
    \raggedright Jurisdiction & \raggedright Failure handling and stopping & \raggedright Pedestrian access requirements & \raggedright Reporting requirements \tabularnewline
    \midrule
    \raggedright Washington, D.C. \cite{dccode2026} & \raggedright Off-roadway stop if operator cannot take control; owner must ``promptly remove'' it & \raggedright No unreasonable interference with traffic, which includes pedestrians & \raggedright Routes, deliveries, and collisions; not disclosed \tabularnewline
    \addlinespace
    \raggedright San Francisco, CA \cite{sfcode794} & \raggedright Operator within 30~ft during testing & \raggedright Sidewalk with 6~ft of effective width, or with room for the device and an accessible path & \raggedright Monthly, including malfunctions and complaints \tabularnewline
    \addlinespace
    \raggedright Washington State \cite{rcw4675} & \raggedright Braking system for a controlled stop; no removal requirement & \raggedright No width requirement & \raggedright Injuries or reportable damage, to local police within 48~h \tabularnewline
    \addlinespace
    \raggedright Miami Beach, FL \cite{miamibeach2026} & \raggedright At most 30 consecutive minutes idle on a sidewalk, except in delivery or retrieval & \raggedright No obstruction of pedestrian movement, building access, ADA ramps, or transit stops & \raggedright Not described in the source \tabularnewline
    \addlinespace
    \raggedright Glendale, CA (pilot) \cite{glendale2026council} & \raggedright Response to malfunctions on sidewalks and crosswalks within 30~minutes & \raggedright Pedestrian clear zone of at least 4~ft; no parking on sidewalks or curb ramps & \raggedright Monthly, including disabled devices and response times \tabularnewline
    \bottomrule
  \end{tabular}
\end{table*}

\begin{figure*}[t]
  \centering
  \includegraphics[width=\textwidth,alt={Two panels. The first shows cumulative curves on a logarithmic time axis. Among reports recorded as removed, e-scooter report closures reach 30 percent at one day and half at 1.8 days. Other obstruction reports follow a similar curve, and bicycle reports reach half at 6.0 days. A dashed line at 30 minutes lies to the left of all three curves. The second shows stacked bars: removal is recorded for 35.3 percent of e-scooter, 12.2 percent of bicycle and 7.7 percent of other obstruction reports, and the largest segment in each bar is not found or not actionable.}]{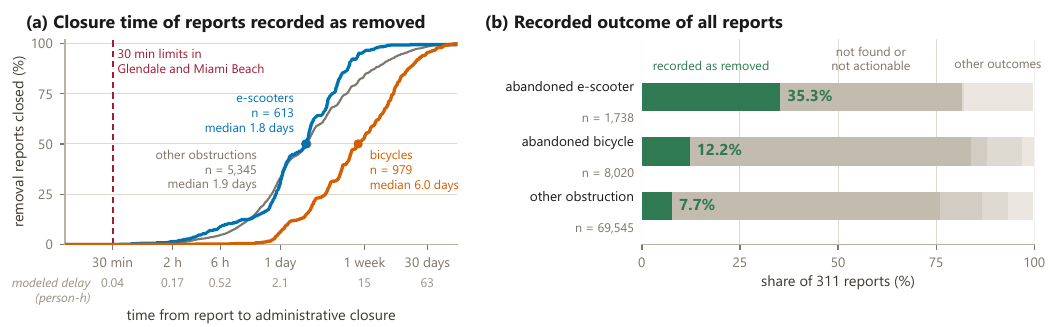}
  \caption{Study~3, municipal records. (a) Cumulative distribution of report-to-closure times among New York 311 reports recorded as removed. The dashed line marks Miami Beach's 30-minute idling limit and Glendale's 30-minute malfunction response limit. Below the axis is the median simulated added pedestrian delay, in person-hours, under hypothetical dwell times for the Study~1 stop-in-place baseline. (b) Recorded outcomes for all reports by obstruction type.}
  \Description{Two panels. The first shows cumulative curves on a logarithmic
  time axis. Among reports recorded as removed, e-scooter report closures reach 30 percent at one day and half at 1.8 days. Other obstruction reports follow a similar curve, and bicycle reports reach half at 6.0 days. A dashed line at 30 minutes lies to the left of all three curves. The second shows
  stacked bars: removal is recorded for 35.3 percent of e-scooter, 12.2 percent
  of bicycle and 7.7 percent of other obstruction reports, and the largest
  segment in each bar is not found or not actionable.}
  \label{fig:study3}
\end{figure*}

\section{Study 3: Rules and Municipal Records}
\label{sec:study3}

\subsection{Method}
Study~3 examines existing requirements for restoring access when onboard repositioning is insufficient, and what municipal records reveal about obstruction handling. We selected five US jurisdictions with provisions on stopped devices, sidewalk space, or device limits and reviewed their rules: the codes of Washington, D.C., San Francisco, and Washington State, a press report of a 2026 ordinance in Miami Beach, Florida, and the council documents of a 2026 pilot program in Glendale, California.

We then analyze how New York handles reports of other objects on the sidewalk. The city's 311 system contains 79{,}303 such reports between January 2023 and July 2026: 1{,}738 on abandoned e-scooters, 8{,}020 on abandoned bicycles, and 69{,}545 on obstructions such as cones, refuse, and merchandise \cite{nyc311}. E-scooters are the closest analogy, as small vehicles left in pedestrian space, although the reports do not record their owners and a robot has an operator who can locate and retrieve it. For reports that record a removal and a valid closure date, we compute the time from report to administrative closure. Using ordered phrase rules, we classify the resolution text of all reports as removed, not found or not actionable, notice issued, referred or duplicate, or not stated. The rules test negative wordings such as ``not eligible for removal'' first and cover at least 99.7\% of the reports of each type.

\subsection{Results}
\paragraph{Rules.}
Two recent city measures set limits of 30~minutes (Table~\ref{tab:rules}), Miami Beach on idling and Glendale on malfunction response. Washington, D.C., requires an off-roadway stop when the operator cannot take control after a failure and prompt removal by the owner, but specifies neither a deadline nor a suitable sidewalk position. Washington State specifies controlled stopping but no subsequent removal requirement. Three sources set pedestrian access requirements that resemble our criteria. Glendale's operating agreement treats a device that reduces the pedestrian clear zone to less than 4~ft as an obstruction hazard, consistent with our 1.22~m width criterion, and lets the city remove such a device at the operator's expense. San Francisco allows testing on sidewalks with 6~ft of effective width or room for both the device and an accessible path. The 6~ft threshold (1.83~m) is close to the 1.82~m required by our width condition for a 0.60~m robot before accounting for frontage and furniture. Miami Beach prohibits obstruction of ramps, building access, and transit stops, consistent with our feature criterion. San Francisco and Glendale require monthly malfunction or response-time reports, but none of the five sources requires recording access restoration times.

\paragraph{Closure times.}
Among reports recorded as removed, the median time from report to administrative closure is 1.8 days for e-scooters, 1.9 days for other obstructions, and 6.0 days for bicycles (Figure~\ref{fig:study3}a). None of the 613 e-scooter reports that record a removal was closed within 30 minutes. The figure also illustrates median added pedestrian delay under hypothetical dwell times using the Study~1 stop-in-place baseline, with demand held constant over time.

\paragraph{Recorded outcomes.}
Of all reports, 8.8\% record a removal (Figure~\ref{fig:study3}b). Among e-scooter reports, 35.3\% do, and 46.2\% state that the condition was not found. Of the latter, 62.4\% were closed more than a day after reporting. The object may have been moved in the meantime or missed by responding personnel. These records cannot establish whether or when pedestrian access was restored.

\section{Discussion}

\subsection{When a Failure Counts as Resolved}
Models of failure handling in HRI describe how a failure is communicated, understood, and resolved \cite{honig2018understanding}. Our framework adds the question of when a failure counts as resolved for the people around the robot. For pedestrians, the obstruction ends when they can pass again, which may happen before the robot recovers or long after its delivery has been reassigned. This view brings decisions into failure handling that lie outside the interaction itself: which position the robot seeks, which streets it uses, and who comes to move it. The same view extends accounts of how people accommodate robots on the street \cite{pelikan2024encountering}. Stepping aside for a passing robot takes a moment, whereas people who meet a stopped robot may not know how long the obstruction will last.

This distinction has implications for how failure handling is evaluated. The terminal footprint and its dwell time characterize the spatial and temporal burden on pedestrians. An evaluation should therefore examine whether an accessible route remains available after fallback and, if not, how long it takes to restore access. These outcomes complement conventional measures of task completion and robot recovery.

\subsection{Implications for Design and Deployment}
Our results point to three questions that designers, operators, and permit offices can ask before a robot is deployed.

\emph{Does the stopping objective account for the people who need to pass?} Pulling over to the curb produced a compliant stop in about half of the simulated failures and maximizing clear width in about two thirds. Explicitly accounting for access features improved compliance, although the benefit depended on map completeness. Access features should therefore be part of the stored map, since a failure can impair online detection. For a robot that may lose all movement, the stopping position is decided while it still drives: traveling along one side of the passage achieved compliance rates close to those of pulling over to that side after the failure. Path planning could therefore also consider how much access an unexpected stop along the route would leave. 

\emph{Where along the route can a robot stop while preserving pedestrian access?} Operators and permit offices can screen routes for stopping space as well as for navigation. Because stopping space and the Robotability Score were nearly uncorrelated in New York, one cannot stand in for the other. Our width condition can serve as a first screen. Using recorded widths and an assumed frontage allowance, it flagged every simulated block without a compliant pose, but also some blocks with one, so flagged segments require further inspection. Where a segment offers no suitable position, the deployment plan can rely on a narrower robot, another route, or faster retrieval. Because common sidewalk widths differ between cities, robot size limits should account for local conditions.

\emph{Who restores access when the robot cannot, and how is it documented?} Where rules assign removal responsibility, this duty falls on the owner or operator. Field staff could move reach-limited robots to compliant stopping positions, whereas street-limited failures may require removal from the block. Requests for bystander assistance shift work to pedestrians \cite{lee2025stopgap} and should only supplement the operator's response. Operator records should distinguish notification, restoration of pedestrian access, and final retrieval. Access may be restored before retrieval, so a limit such as 30~minutes should specify which event it refers to.

\subsection{From Clear Width to Lived Access}
Our criteria identify stopping positions that fall short of published accessibility benchmarks. Meeting them does not establish that a position works for a particular person. A robot that leaves 1.22~m can still stand on the only even surface, hide an approaching cyclist, or interrupt the edge that a blind pedestrian follows. A narrower gap may be passable for some wheelchair users and impassable for others. When a gap is too narrow, the person concerned has to turn back, wait, or enter the roadway, and our criteria do not distinguish between these outcomes. Project Sidewalk included input from people with mobility impairments \cite{saha2019projectsidewalk}, and co-design studies have begun to do so for delivery robots \cite{han2024codesign,boadi2026pluriversal}. Future studies could involve pedestrians with different disabilities in evaluating robot stopping positions on site.

\subsection{Toward a Deployment Study}
A deployment study would log, for each failure, its type and location, residual mobility, initial and terminal poses, and intervention timeline. Linking these logs to local sidewalk geometry would allow researchers to estimate the sets of compliant and reachable poses and classify each failure by its limiting capacity. Combined with pedestrian volumes, the logs could then estimate potential pedestrian exposure to each class of failure, and thus where more residual mobility, another route, or faster retrieval would help most. Operators hold failure and intervention logs, permit offices hold operating-area and compliance records, and city agencies maintain sidewalk inventories and pedestrian counts. Glendale's reporting duty suggests that permits can bring some records together, although disclosure restrictions such as those in Washington, D.C., may limit researchers' access.

\subsection{Limitations}
\label{sec:limitations}
Study~1 uses simulated corridors and simplified models of repositioning and pedestrian delay, assuming local control and knowledge of access features. Actual failure locations and pre-failure trajectories may differ from those modeled here. Snow would reduce the usable space and hinder repositioning. New York requires property owners to clear a path at least 4~ft wide \cite{nycsnow}, and the reference robot would leave only 0.65~m of a path of that width. Study~2 relies on recorded widths, nominal object sizes, and an assumed frontage allowance, excluding temporary obstructions, street-crossing links, and access features other than curb ramps. Cross-city comparisons are also sensitive to the precision of recorded widths. Study~3 uses reports of nonrobot obstructions from one city and a limited set of regulations. Finally, none of the studies involved sidewalk users.

\section{Conclusion}
A failed sidewalk robot occupies pedestrian space until it is moved. We proposed a framework that explains the consequences of failure through robotic residual mobility, urban spatial affordance, and institutional restoration capability. In simulation, a few meters of movement reduced width conflicts, and with the same 2~m budget, access-aware repositioning increased compliance to 75.9\%, compared with 64.7\% for maximizing clear width alone. However, 28.0\% of New York's sidewalk length lies on segments with no width-compliant position, a spatial constraint poorly captured by the Robotability Score. Recent city rules set 30-minute limits on idling or malfunction response, while municipal reports on other obstructions take days to close and rarely document access restoration. For robots in shared public space, failure handling should be evaluated in terms of pedestrian access as well as robot recovery.

\clearpage
\balance

\bibliographystyle{ACM-Reference-Format}
\bibliography{refs}

\end{document}